\pdfoutput=1
\documentclass[letterpaper, 10 pt, conference]{ieeeconf}
\IEEEoverridecommandlockouts
\usepackage{amsmath,amssymb}
\usepackage{graphicx}
\usepackage{xcolor}
\usepackage{booktabs}
\usepackage{colortbl}
\usepackage{tabularx}
\definecolor{oursrow}{HTML}{E6F0FB}
\usepackage{cite}
\usepackage[hidelinks]{hyperref}
\newcommand{\researchq}[1]{\emph{#1}}

\begin{document}
\bstctlcite{AFP:BSTcontrol}

\title{\LARGE \bf A Policy That Has Never Seen Its Robot:\\ Action Fields for Visuomotor Imitation\thanks{\raggedright This work has been submitted to the IEEE for possible publication. Copyright may be transferred without notice, after which this version may no longer be accessible.}}

\author{Qilin Zhong$^{1}$, Xuji Zhang$^{1}$, Zichen Zhang$^{1}$, Jian Di$^{1}$, Kun Li$^{2}$, Zerui Li$^{3,\dagger}$, and Wenjun Lv$^{1}$%
\\[4pt]
{\normalsize $^{1}$University of Science and Technology of China}\\
{\normalsize $^{2}$Institute of Advanced Technology, University of Science and Technology of China}\\
{\normalsize $^{3}$Institute of Artificial Intelligence, Hefei Comprehensive National Science Center}\\[2pt]
{\small $^{\dagger}$Corresponding author}
}

\makeatletter
\newcommand{\captionof}[1]{\def\@captype{#1}\caption}
\makeatother
\newsavebox{\afptabbox}
\newcommand{\afptabnote}[2][\wd\afptabbox]{\par\vskip 4pt\parbox{#1}{\footnotesize #2}}
\newcommand{\afpteaser}{\setbox0=\vbox{\hsize=\textwidth\centering
    \includegraphics[width=\textwidth]{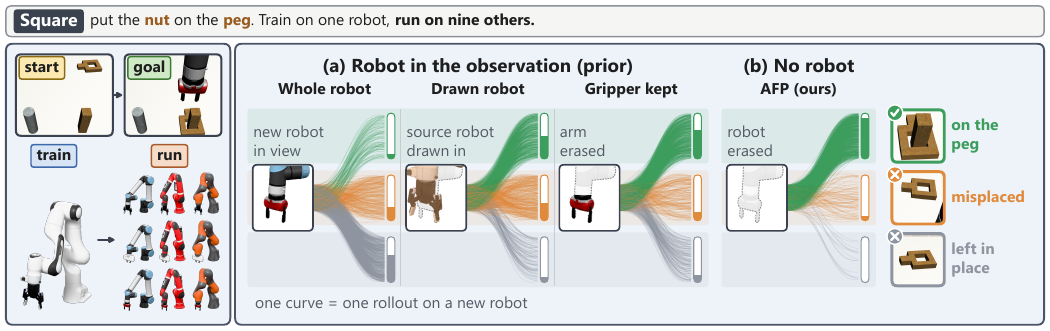}\par
    \captionof{figure}{\textbf{Overview of AFP.} In the simulated Square task, a policy trained only on the robot on the left runs without retraining on nine new robots, three arms each with three
      grippers. From left to right, the prior approaches in (a) keep
      the whole new robot, replace it with a drawn source robot, or keep only the gripper, while AFP in (b) erases the
      whole robot. Each curve is one rollout on a new robot, 900 per column. The end of a curve marks the nut's final
      state, and the bar at the end of each band gives the share of rollouts ending in that state.}
    \label{fig:teaser}\par
    \vskip 4pt}\dimen0=\dimexpr\ht0+\dp0\relax
  \nointerlineskip\box0
  \vskip\dimexpr\baselineskip*\numexpr(\dimen0+\baselineskip/2-1)/\baselineskip\relax-\dimen0\relax}
\IEEEaftertitletext{\afpteaser}

\maketitle
\thispagestyle{empty}
\pagestyle{empty}

\begin{abstract}
Visuomotor policies remain bound to the robot that collected their demonstrations, arm and gripper alike. Cross-embodiment methods remove the robot from the observation but leave a rendered substitute or the real gripper in it to convey the robot--scene relation. However, the policy then still relies on a robot in its view. To address this, we propose the Action Field Policy (AFP), which expresses this relation through where its output is read rather than through the observation or the gripper's position on the table as an input. For every cell of a top-down grid over the table, AFP predicts the action chunk the gripper would execute there and executes only the one at the gripper's cell. Its observation is a heightmap built from \mbox{RGB-D} images with the arm and the gripper deleted. Experiments show that policies trained on a single robot transfer zero-shot to nine simulated robots while retaining 86--100\% of their source success rates and from a real xArm7 to a Dobot CR5A while retaining 84--100\%, exceeding the best baseline on every task.
\end{abstract}


\section{Introduction}

Visuomotor policies such as Diffusion Policy and ACT learn manipulation skills from a few dozen
demonstrations~\cite{chi2023diffusion,zhao2023act}, yet the skills remain bound to the robot on which they were
demonstrated. Even with the task and scene unchanged, a policy trained on one arm loses most of its success rate on
another, and nearly all of it when the gripper also changes~\cite{chen2024mirage}. Demonstrations are costly;
reusing them requires a policy that is invariant to the arm and the gripper executing it.

Because the robot dominates the image and moves with the actions, policies readily exploit its appearance as a shortcut~\cite{dehaan2019causal,fang2026ved}. Cross-embodiment methods therefore remove the robot from the observation. One
family erases the whole robot and draws a substitute in its place, such as a re-rendered source robot or a composite
mask~\cite{chen2024mirage,lepert2025shadow,chen2024roviaug}; the other erases or crops away only the arm and keeps the gripper as a visual or geometric reference~\cite{mirjalili2025arro,wilcox2025adapt3r,wang2026palm}.

Both families, however, retain robot information in the observation, so the policy remains bound to a particular
embodiment. A substitute makes the policy depend on a drawn robot, and the required inpainting and redrawing generalize poorly to visually complex backgrounds and to source and target robots that differ substantially~\cite{lepert2025shadow}. A retained gripper ties the input to that particular gripper, so replacing the
gripper changes the input.

The retained robot information is not easily removed, because it conveys how the robot is positioned relative to the objects in the scene, such as the distance between them and the direction of approach, and thereby provides the spatial and interaction
grounding that manipulation requires~\cite{fang2026ved}. Once the robot information is erased from the observation
entirely, this relation disappears with it.

To address these challenges, we ask not how to retain or replace the robot in the observation, but whether it needs
to appear there at all (Fig.~\ref{fig:teaser}):

\researchq{Can a policy observe a scene view that does not change with the embodiment, yet still act on the relation
between the robot and the scene?}

Our key insight is that the relation between the robot and the scene need be neither shown in the observation nor
supplied by inputting the gripper's position on the table: it can be expressed by where the policy's output is read. If a policy predicts an
action for every location in the scene, executing the one at the gripper's location suffices, and the robot can
be removed from the observation entirely.

Building on this insight, we present the Action Field Policy (AFP), whose observation contains no robot at all.
Its scene view is a robot-erased heightmap: a top-down heightmap built from RGB-D images with the arm and the
gripper deleted, in which occluded cells keep their scene-memory values without an occlusion flag, so no robot
outline remains. The pose and opening lost with the gripper~\cite{fang2026ved} are restored as scalars shared by
all cells, namely its height, orientation and last open/close command. The robot--scene relation is instead
expressed by an action field. For every cell of the heightmap, AFP predicts, from the scene around that cell, the
action chunk that the gripper would execute if it were there, and it executes only the one at the gripper's cell.
The gripper's position on the table is not an input and only selects which cell is read, while what is read
depends on the surrounding scene, so the relation is carried by where the field is read. Every cell is computed
from the heightmap by the same convolutions, so although only the gripper's cell is supervised, what is learned
there applies to every cell, including positions the source robot never visited.

AFP lets the same policy run directly on a new robot, with
neither data from it nor retraining (Fig.~\ref{fig:pipeline}). Our contributions are as follows:
\begin{itemize}
\item We construct the robot-erased heightmap, a scene view from which the arm and the gripper are deleted, so that
  it barely changes when either is replaced.
\item We propose the action field, which expresses the robot--scene relation through where the policy's output is
  read, so that the robot need not appear in the observation.
\item We show that policies trained on a single robot transfer zero-shot to nine simulated robots while retaining
  \mbox{86--100\%} of their source success rates and from a real xArm7 to a Dobot CR5A while retaining 84--100\%,
  exceeding the best baseline on every task.
\end{itemize}

\section{Related Work}

\textbf{Cross-embodiment transfer.} Prior work transfers policies across robots mainly through data or through the observation. Data-driven methods fine-tune or co-train on target-robot data, share modules across robots or condition on the robot's hardware~\cite{devin2017modular,chen2018hcp,patel2025getzero}, or train generalist policies on large multi-embodiment
datasets~\cite{oxe2023,octo2024,doshi2024crossformer,wang2024hpt,black2024pi0,zha2026lap}, all of which need data from the target robot or from many robots. Observation-side methods instead operate on the robot in the observation,
drawing a substitute in its place~\cite{chen2024mirage,lepert2025shadow,chen2024roviaug}, keeping the gripper as a
reference~\cite{mirjalili2025arro,wilcox2025adapt3r,wang2026palm}, masking the robot while leaving its
outline~\cite{hu2022know,piseno2026cloak}, or rendering a canonical stand-in for the
gripper~\cite{kareer2024egomimic,fang2026ved,xu2026lidea}. Among them, the composite masks of~\cite{lepert2025shadow} require the
target robot to be known at training time~\cite{piseno2026cloak}. AFP, in contrast, is trained on a single source robot, deletes both
the arm and the gripper, and draws nothing in their place.

\textbf{Spatial action representations and fields.} Prior work often represents actions over space to exploit the
spatial structure of the scene. Dense action maps, aligned with the observation, anchor actions on local visual features to decide where to act~\cite{zeng2018vpg,zeng2020transporter,shridhar2021cliport,zhou2023hacman,huang2026amp} or to predict the next
keyframe~\cite{shridhar2022peract,goyal2023rvt,gervet2023act3d}.
Vector fields learned from demonstrations yield reactive motion but are defined over the robot's state and mostly
address a fixed scene~\cite{khansari2011seds,urain2020imitationflow}. Equivariant policies transform their outputs
with the scene and thereby carry learned skills over to transformed
scenes~\cite{yang2024equivact,wang2024equidiff}. The action field also represents actions over space, but
it is defined on a grid over the scene, and each cell gives the action chunk the gripper would execute if it were in that cell.

\textbf{Scene representations for manipulation.} How the scene is represented also determines how the robot appears
in the policy's observation. Top-down heightmaps~\cite{zeng2018vpg,zeng2020transporter} and 3D
representations such as point clouds and voxels~\cite{shridhar2022peract,ze2024dp3,wilcox2025adapt3r,ke2024diffuser} give policies a
geometric description of the scene. Such representations typically restrict the scene to the workspace or the table,
and some also use proprioception to crop most of the arm while the gripper remains in the scene~\cite{wilcox2025adapt3r}.
AFP's heightmap construction instead deletes the arm and the gripper from the RGB-D images before fusion and fills the hidden
cells from a scene memory without marking them, so no outline of the robot remains.

\section{Action Field Policy}

\begin{figure*}[t]
  \vspace*{5.2pt}
  \centering
  \includegraphics[width=\textwidth]{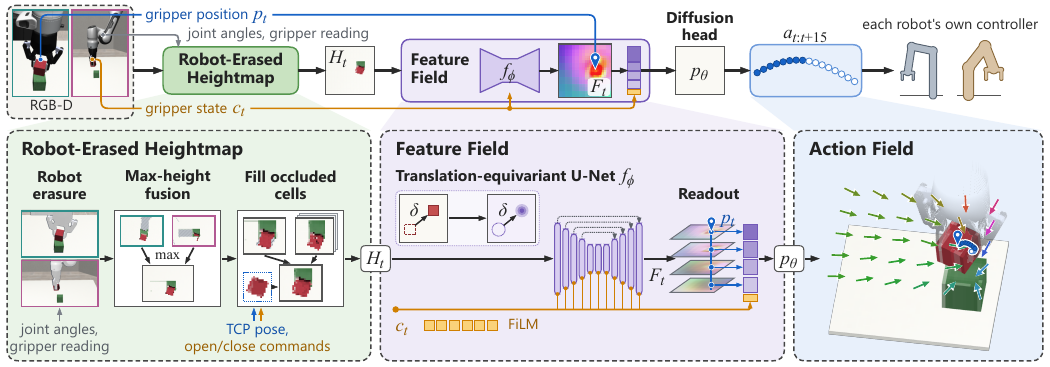}
  \caption{\textbf{Pipeline of AFP.} AFP deletes the robot from the points of both cameras, fuses the
    remaining points into the robot-erased heightmap $H_t$, and fills occluded cells from memory or, for a grasped object, with its
    cells carried along with the tool center point (TCP). A
    translation-equivariant U-Net, modulated by the gripper state $c_t$, computes the feature field $F_t$ from $H_t$; the
    policy reads it only at the gripper's cell $p_t$ and generates an action chunk for the robot's own controller. The
    action field in the figure is obtained by applying this readout at every cell; its arrows show direction only.}
  \label{fig:pipeline}
\end{figure*}

AFP is trained on demonstrations from a source robot and runs on target robots whose arm, gripper or both differ,
without any data from the target robot. For the erasure it needs only the robot model, joint angles and camera calibration, and for execution only the grasp-point offset of the target gripper. At every step, AFP deletes
the arm and the gripper from the RGB-D images of two calibrated cameras, fuses the remaining points into a
robot-erased heightmap $H_t$, computes a feature field over the whole table and reads the action chunk at the
gripper's cell (Fig.~\ref{fig:pipeline}). The heightmap $H_t$ covers a $0.64\,\mathrm{m}$ square of the table in the robot's base
frame with $128 \times 128$ cells of $5\,\mathrm{mm}$, and each cell stores five channels: the height of the highest
visible point above the table, the RGB color of that point and an occupancy bit (height above $5\,\mathrm{mm}$). The
proprioceptive signals have separate roles. The joint angles and the gripper reading serve only the erasure. The
horizontal position of the tool center point (TCP), written $p_t$ in continuous cell coordinates of $H_t$, is not a network input but sets where the field is read. The pose and opening that are lost with the
gripper~\cite{fang2026ved} are restored as the gripper state, six scalars shared by all cells,
\begin{equation}
  c_t = \big[\, z_t,\ \sin 2\psi_t,\ \cos 2\psi_t,\ a^x_t,\ a^y_t,\ g_{t-1} \big]^\top,
  \label{eq:scalars}
\end{equation}
namely the TCP's height above the table, its yaw $\psi_t$ encoded by the sine and cosine of $2\psi_t$ (consistent with
the half-turn symmetry of a parallel gripper), the two horizontal components of the approach axis, and the last
open/close command. An action chunk $a_{t:t+15}$ holds 16 steps, each consisting of the TCP's position and orientation
offsets relative to the start of the chunk (three dimensions each) and an open/close command; only the first 8 steps are executed.

\subsection{Action Field}

\begin{figure}[t]
  \centering
  \includegraphics[width=\columnwidth]{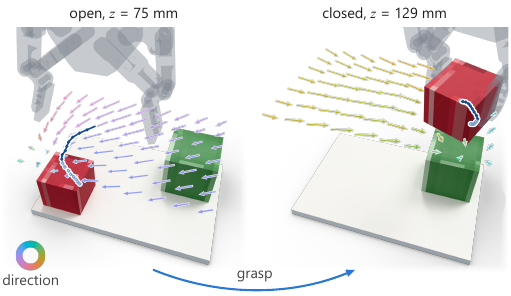}
  \caption{\textbf{Action fields before (left) and after (right) the grasp.}
    Two time steps of one successful Stack episode on the source robot. Before the grasp the arrows converge on the red
    block to be grasped, and after the grasp on the green block that the red block is to be placed on. The dots trace
    the 16-step action chunk read out at the gripper's cell, and the filled dots mark the first 8 steps, which are
    executed; $z$ is the gripper's height above the table.}
  \label{fig:field}
\end{figure}

Once the robot is removed, the observation no longer contains the gripper's position relative to the objects,
yet the action depends on exactly this relative position. The action field assigns to every cell of the table the action chunk the gripper would execute if it were in that cell (Fig.~\ref{fig:field}), and the policy executes only
the one at the gripper's cell, so this relative position is expressed by where the field is read.

\textbf{Per-cell conditional prediction.} A conventional
policy models $\pi(a_t \mid o_t, s_t)$, with the gripper's position implicit in the observation $o_t$ or the state $s_t$.
AFP instead computes a feature field
\begin{equation}
  F_t = f_\phi(H_t, c_t) \in \mathbb{R}^{128 \times 128 \times 128}
\end{equation}
and generates the action chunk from its readout at $p_t$,
\begin{equation}
  a_{t:t+15} \sim p_\theta\big(\,\cdot \mid r(F_t, p_t),\, c_t\big),
\end{equation}
where $r(F, p)$ samples $F$ at $p$. Reading out and generating a chunk at every cell instead of only at $p_t$ gives the action field
(Figs.~\ref{fig:pipeline} and~\ref{fig:field}); at run time only the chunk at $p_t$ is generated. The actions are offsets relative
to the start of the chunk and carry no absolute position. The orientation offset is expressed in a swing-twist
decomposition, in which the swing is described by the two horizontal components of the approach axis ($a^x$ and $a^y$
in~\eqref{eq:scalars}) and the twist is the yaw about the vertical. At execution, the two offsets are added directly
to the swing and the twist of the orientation at the start of the chunk, respectively.

\textbf{Translation-equivariant feature field.} The network $f_\phi$ is a fully convolutional U-Net~\cite{ronneberger2015unet}
that takes the five heightmap channels and outputs a 128-channel feature field at full resolution. Because it has no
coordinate channels and a translation on the table is, up to occlusion, a translation of the top-down heightmap, the
field is approximately equivariant to translations on the table:
$f_\phi(T_\delta H_t, c_t) \approx T_\delta f_\phi(H_t, c_t)$ for a shift $T_\delta$ by $\delta$ cells, where the
deviation comes from the strides of the coarser layers and the border of the map. When the scene and the gripper shift
together, the readout therefore hardly changes, and since the actions are offsets, neither does the chunk. The
scalars $c_t$ are embedded by a small MLP to modulate every residual block through FiLM~\cite{perez2018film} with
zero-initialized scale and shift, and are also appended directly to the readout vector; both routes are identical at
every cell and carry no horizontal position. The readout bilinearly samples the final field and three coarser decoder layers
($16^2$, $32^2$, $64^2$, each reduced to 32 channels) at $p_t$, concatenates the samples with $c_t$ into 230 values,
and linearly projects them to 512 dimensions for the diffusion action head $p_\theta$.

\textbf{Single-cell supervision.} The denoising loss is computed only at the gripper's cell. With $a^k$ the demonstrated
chunk $a$ noised at diffusion step $k$ and $\epsilon_\theta$ the noise predicted by the diffusion head,
\begin{equation}
  \mathcal{L} = \mathbb{E}_{k,\epsilon}\,\big\| \epsilon - \epsilon_\theta\big(a^k, k, r(F_t, p_t), c_t\big) \big\|^2 .
\end{equation}
The other cells are not supervised directly, but they are computed with the same convolutional weights, so what is
learned at the gripper's cell applies across the whole table, including positions the source robot never visited. During training, the heightmap and the readout position are also
shifted together by up to $\pm 8$ cells, which changes where the gripper lies on the map but not the scene around it.

\subsection{Robot-Erased Heightmap}
\label{sec:heightmap}

For the policy not to be bound to a particular embodiment, the scene view it observes must not change with the
embodiment and so must keep no trace of the arm or the gripper, whether a drawn substitute, a retained gripper or the
hole left by erasure. The heightmap construction therefore deletes the robot before fusion, fills the occluded cells from a scene
memory, and moves the grasped object with the gripper.

\textbf{Robot erasure.} Before the points of the two cameras are binned, those of the arm and the gripper are deleted.
In simulation they are deleted by the simulator's instance segmentation, with the mask dilated by one pixel. On
hardware, the robot model is posed at the joint angles interpolated to each frame's exposure time; the points inside
its dilated projected silhouette are deleted, and so are the remaining points inside a voxelized volume around the
robot.

\textbf{Max-height fusion and scene memory.} After the robot is deleted, cells differ in their visibility from the two
cameras, and some are temporarily seen by neither. A visible cell takes the height of the highest remaining point over
the cameras,
\begin{equation}
  h_t(u) = \max_{k}\, \max_{x \in P_k(u)} z(x),
\end{equation}
where $P_k(u)$ are the points of camera $k$ in cell $u$. Every observed point lies on a real surface and so cannot lie above the highest surface in the cell; the highest point therefore comes closest to that surface's true height. Cells that are not
visible, typically those under the arm, keep the values stored in the scene memory. For a cell in which a camera may see only the side of an object under the arm, that camera's reading is discarded, and an oblique camera overwrites the memory only when the height changes by more than $3\,\mathrm{mm}$. Since a mask of the hidden
cells would have the shape of the arm, no such channel is kept and the holes are filled from memory alone, so the
observation retains no outline of the robot.

\textbf{Rigid object carry.} A grasped object is mostly hidden by the gripper, and its hidden cells would show the table
or stale memory. After four consecutive close commands, the cells of the grasped object (above the table and connected
to the cell under the TCP) are stored in the TCP frame and then move rigidly with the TCP. They fill only cells that no
camera sees through (a camera sees through a cell when the surface it measures lies more than $1\,\mathrm{cm}$ behind the carried object's estimated top surface), never overwrite
measured cells and never enter the memory.

\section{Experiments}

We evaluate in simulation and on hardware whether AFP transfers to new arms and grippers without any data from the
target robot, and test the role of each of its two mechanisms.

\subsection{Experimental Setup}

\begin{figure}[t]
  \vspace*{7.2pt}
  \centering
  \includegraphics[width=\columnwidth]{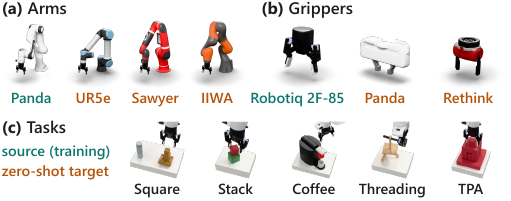}\caption{\textbf{Simulated embodiments and tasks.} (a)~The arms, each with the Robotiq 2F-85, and (b)~the
    grippers; teal marks the source robot used for training and orange the zero-shot targets. (c)~Each task at the end
    of a successful episode on the source robot.}
  \label{fig:simsetup}
\end{figure}

\begin{table}[t]
  \centering
  \footnotesize
  \setlength{\tabcolsep}{3pt}
  \caption{Compared Methods}
  \label{tab:baselines}
  \begin{tabularx}{\columnwidth}{l>{\raggedright\arraybackslash}Xl}
    \toprule
    Method & Robot seen by the policy & Input \\
    \midrule
    Vanilla DP & Whole robot & RGB \\
    Mirage & Drawn source robot & RGB \\
    ARRO & Fingers kept & RGB \\
    Adapt3R & Gripper kept (point cloud) & RGB-D \\
    \rowcolor{oursrow} AFP (ours) & None & Heightmap from RGB-D \\
    \bottomrule
  \end{tabularx}
  \afptabnote[\columnwidth]{The part of the robot each policy sees, and its input.}
\end{table}

\textbf{Simulation tasks and embodiments.} All demonstration replays and evaluations run through one execution layer. It adds the offsets of a chunk to the
previously commanded TCP pose, and a blocking operational-space controller tracks the resulting target (gain 150, at
most 10 control steps at 20\,Hz per target, tolerance 3\,mm and 3$^\circ$). The TCP of every gripper sits at the same
place relative to its two fingers as the grasp site of the Panda gripper, and this grasp-point offset is the only quantity the execution layer takes from the target gripper. We use five MimicGen tasks~\cite{mandlekar2023mimicgen} in
robosuite~\cite{zhu2020robosuite}, in their D0 variants: Square, Stack, Coffee, Threading and Three Piece Assembly
(TPA). For each task, MimicGen demonstrations are replayed through this execution layer on a Panda with a Robotiq
2F-85 gripper, and 200 successful ones are kept as the training data of every method. The arms are the
Panda (source), UR5e, Sawyer and IIWA; the grippers are the Robotiq 2F-85 (source), the Panda gripper and the
Rethink gripper (Fig.~\ref{fig:simsetup}). Every method is evaluated on the source robot and on nine target
combinations, the three target arms each with the three grippers.

\begin{figure*}[t]
  \vspace*{16.8pt}
  \centering
  \includegraphics[width=\textwidth]{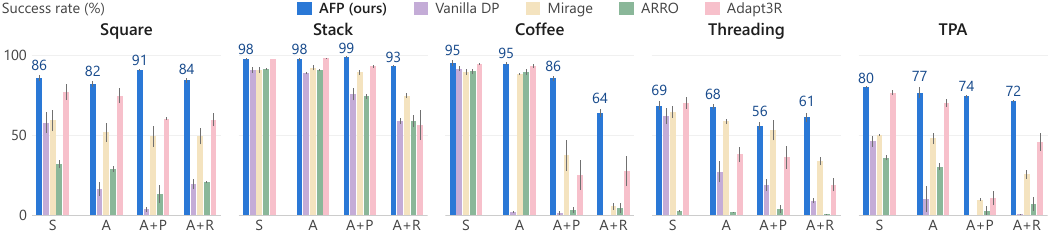}\caption{\textbf{Main results.} Success rates of all methods on the five tasks. S is the source robot, the
    Panda with the Robotiq 2F-85. A, A+P and A+R denote the target arms with the source, the Panda and the Rethink
    gripper, respectively; their success rates are averaged over UR5e, Sawyer and IIWA. Error bars show $\pm 1$ standard error of the mean over the three seeds.}
  \label{fig:main}
\end{figure*}

\textbf{Baselines.} Table~\ref{tab:baselines} lists, for each method, the part of the robot its policy sees and the input it takes. \emph{Vanilla DP}~\cite{chi2023diffusion} uses the image encoder of Diffusion Policy, a ResNet-18 per camera. It takes the unmodified RGB images of the same two third-person cameras as AFP (agentview and sideview at their robosuite default poses) together with proprioceptive input consisting of the end-effector pose and the gripper opening. \emph{Mirage}~\cite{chen2024mirage} is applied at test time to the Vanilla DP checkpoint. It erases the target robot with the simulator's exact segmentation, inpaints the hole, composites by depth the source robot rendered by the same simulator at the target's TCP pose, and passes the proprioception of this rendered robot to the policy. \emph{ARRO}~\cite{mirjalili2025arro} differs from Vanilla DP only in its images, which keep only the finger and object pixels of the two views (segmented with the simulator's ground truth) and replace the rest with a colored grid modeled on the original paper. With no code available, we rebuilt it from~\cite[Sec.~III-B, Fig.~1(d)]{mirjalili2025arro}. \emph{Adapt3R}~\cite{wilcox2025adapt3r}, reimplemented following its official code, turns the agentview and wrist RGB-D images into a point cloud in the end-effector frame and takes the same proprioception as Vanilla DP.

\begin{table}[t]
  \vspace*{6.5pt}
  \centering
  \footnotesize
  \setlength{\tabcolsep}{4pt}
  \caption{Retained Success in Simulation}
  \label{tab:retention}
  \begin{lrbox}{\afptabbox}
  \begin{tabular}{l*{5}{c}}
    \toprule
    & Square & Stack & Coffee & Threading & TPA \\
    \midrule
    \rowcolor{oursrow} AFP (ours) & 100 & 99 & 86 & 90 & 93 \\
    Mirage & 85 & 94 & 49 & 75 & 55 \\
    ARRO & 66 & 82 & 36 & --- & 38 \\
    Adapt3R & 84 & 84 & 52 & 44 & 55 \\
    Vanilla DP & 23 & 82 & 1 & 30 & 8 \\
    \bottomrule
  \end{tabular}
  \end{lrbox}\usebox{\afptabbox}
  \afptabnote{Mean success rate over the nine target robots as a
    percentage of the success rate on the source robot, per task, with success rates averaged over three seeds.
    ---: source success rate below 10\%, ratio not given.}
\end{table}

\looseness=1 \textbf{Evaluation protocol.} Each method is trained with three random seeds, and checkpoints are chosen by
validation on the source robot. Every combination uses the same
100 initial states for every method, with a horizon of 400 steps (500 for TPA). We report the success rate on the
source robot, denoted S, and for each gripper the mean success rate over the three target arms, each averaged over
the three seeds. Comparisons between methods are paired over seeds and initial states.

\begin{figure*}[t]
  \vspace*{17.2pt}
  \centering
  \includegraphics[width=\textwidth]{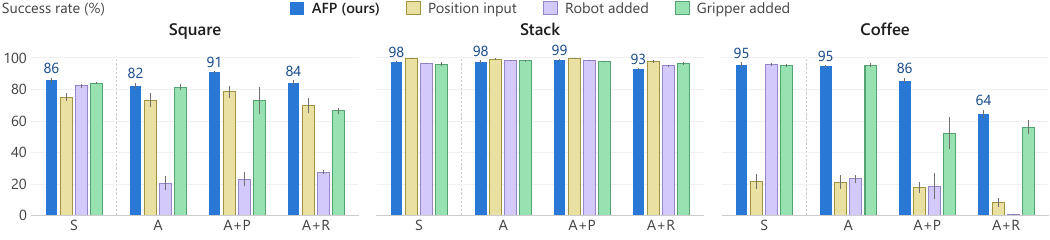}
  \caption{\textbf{Ablations.} Success rates of AFP and three variants, each changing one component, on
    Square, Stack and Coffee. The Position-input variant replaces the readout with a pooled feature and a position
    input, and the Robot-added and Gripper-added variants add heightmap channels that contain the whole robot or only
    the gripper. S, A, A+P, A+R and the error bars are as in Fig.~\ref{fig:main}.}
  \label{fig:ablation}
\end{figure*}

\textbf{Implementation details.} The methods differ only in how they encode the observation, and each encoding is
projected to 512 dimensions to condition the same diffusion head. The head is the conditional 1D U-Net of
Diffusion Policy~\cite{chi2023diffusion} (widths 256/512/1024, kernel size 5, 70.33M parameters), trained as a
DDPM~\cite{ho2020ddpm} (100 steps, noise prediction, squared-cosine schedule) and sampled with 10
DDIM~\cite{song2021ddim} steps. AFP is trained with AdamW for 300 epochs (learning rate $10^{-4}$, weight decay
$10^{-6}$, batch size 64, cosine schedule with 500 warm-up steps, exponential moving average of the weights). The
border exposed by the training shift is filled with the table's median height.

\subsection{Simulation Results}

On average over the nine target robots, AFP retains 86--100\% of its source success rate on the five tasks and the largest share of all methods on every task, whereas the best baseline on each task retains 52--94\% (Table~\ref{tab:retention}). With the source gripper on the target arms, AFP stays within 4 percentage points of its source-robot success rate on all five tasks (Fig.~\ref{fig:main}). With a new gripper, AFP outperforms every baseline in all ten conditions, five tasks with two new grippers each. The gap is especially wide on Coffee: all four baselines succeed in at least 89\% of the episodes on the source robot, yet with a new gripper none exceeds 38\%, while AFP still reaches 86\% and 64\% with the Panda and the Rethink gripper, respectively.

For Vanilla DP, whose observation contains the whole robot (Table~\ref{tab:baselines}), the arm swap alone lowers the success rate markedly on the four tasks other than Stack, from 58, 92, 62 and 46\% to 17, 2, 27 and 10\% on Square, Coffee, Threading and TPA, respectively. The observations of Mirage, ARRO and Adapt3R contain no target arm; with only the arm swapped, the three methods remain close to their source-robot success rates on most tasks, but with a new gripper their success rates fall markedly on most tasks. ARRO and Adapt3R retain the real fingers or gripper, so a new gripper directly changes their input. Adapt3R, the baseline closest to AFP on the source robot, illustrates this most clearly. Except on Square, it is within 4 percentage points of AFP on the source robot, yet it succeeds in only 11\% of the episodes with the Panda gripper on TPA and 56\% with the Rethink gripper on Stack, whereas AFP reaches 74 and 93\%. Mirage replaces the new gripper with a drawn source gripper, but the two grippers differ considerably in shape, so the drawn gripper's contact with the objects may not match that of the real gripper.

\subsection{Ablation Results}

\textbf{Ablation setup.} To test the action field and the robot-erased heightmap separately, we build variants of AFP for each mechanism. Each variant changes only one component and is trained and evaluated on Square, Stack and Coffee (Fig.~\ref{fig:ablation}). The \emph{Position-input} variant tests the action field. It removes the readout. Following the image encoder of Diffusion Policy~\cite{chi2023diffusion}, a spatial softmax pools the features into one vector, to which the scalars and the gripper position $p_t$ (shifted with the training augmentation) are appended, so that the variant becomes a conventional policy $\pi(a_t \mid o_t, s_t)$ with the same U-Net. The \emph{Robot-added} and \emph{Gripper-added} variants test the robot-erased heightmap. They add to AFP's heightmap five channels built from the robot's own points by the same max-height fusion, which contain the arm and the gripper for the Robot-added variant and only the gripper for the Gripper-added variant; the latter corresponds to the methods that keep the gripper. The robot appears only in the added channels and never covers the objects, and the memory and the rigid carry are those of AFP, so these variants differ from AFP only in whether the input contains the robot.

\textbf{Action-field ablation.} The Position-input variant observes the same scene view as AFP, so, as with AFP, its success rate is nearly unaffected by the arm swap, going from 75 to 73\% on Square and from 22 to 21\% on Coffee. Yet on the source robot and after either swap, it succeeds markedly less often than AFP on Square and Coffee: in 70--78\% of the episodes on Square against 82--91\% for AFP, and in at most 22\% on Coffee against 64--95\%. It differs from AFP only in the position readout. Without the readout, the robot--scene relation can reach the policy only through the position input, and the variant's success rate is markedly lower as a result.

\textbf{Heightmap ablation.} On the source robot, where the robot channels of both variants match those seen in training, the Robot-added and Gripper-added variants succeed in 82 and 84\% of the episodes on Square and 96 and 95\% on Coffee, on par with AFP. For the Robot-added variant, a target arm absent from training appears in its robot channels, and its success rate falls sharply with every gripper, to 21--28\% on Square and 0--23\% on Coffee. With only the arm swapped, the gripper channels of the Gripper-added variant match those seen in training, and on both Square and Coffee its success on the target arms is on par with that on the source robot. With a new gripper, which its gripper channels have never shown, its success rate falls to 73 and 66\% on Square and to 52 and 56\% on Coffee with the Panda and the Rethink gripper, respectively. The robot in the input thus makes the policy depend on an appearance that changes with the embodiment, and its success falls once the arm or the gripper differs from the one seen in training, whereas AFP's heightmap erases the whole robot and avoids this dependence.

\subsection{Real Robot: Arm and Gripper Swapped Together}

\begin{figure}[t]
  \vspace*{7.2pt}
  \centering
  \includegraphics[width=\columnwidth]{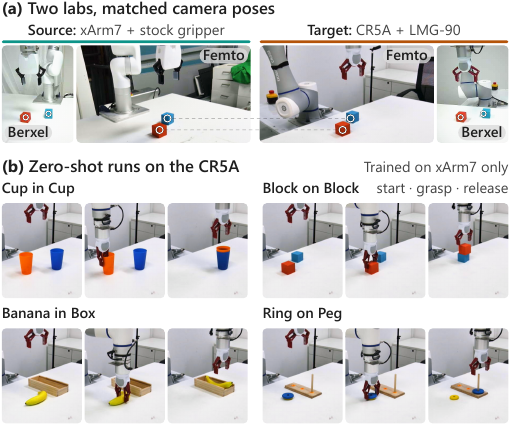}
  \caption{\textbf{Real-robot setup and zero-shot runs on the CR5A.} (a)~The source xArm7 and the target CR5A
    seen by the Femto and the Berxel; rings mark the block centers measured in the xArm7 images, drawn at the same
    pixels in the CR5A images. (b)~Start, grasp and release frames of one CR5A run per task.}
  \label{fig:real}
\end{figure}

\textbf{Setup.} The source robot is a UFactory xArm7 with its stock parallel gripper. The target, located in another
laboratory, is a Dobot CR5A with a Lebai LMG-90 parallel gripper, so both its arm and its gripper differ from those of
the source robot (Fig.~\ref{fig:real}). Two third-person RGB-D cameras, an Orbbec Femto Bolt and a Berxel mHawk 100R, observe
the table, and the pipeline of Sec.~\ref{sec:heightmap} erases the robot from the images of both at 10\,Hz, with joint
angles interpolated to each frame's exposure time. We moved both cameras to the CR5A and aligned them to the poses they
had relative to the xArm7's base. In a leave-one-out check of the CR5A hand-eye calibration, the camera poses move by
at most 1.8\,mm in the optical center and 0.10$^\circ$ in orientation. A closed-loop servo tracks the chunk offsets
in place of the blocking controller used in simulation.

\textbf{Tasks and data.} The four tasks are nesting one cup inside another (Cup in Cup), stacking a block on another
(Block on Block), placing a banana into a wooden box (Banana in Box), and putting a ring onto the peg of a wooden
base (Ring on Peg).
We collected 100 demonstrations per task on the xArm7 and none on the CR5A, and evaluated every method
50 times per task on each robot.

\textbf{Baselines on hardware.} ARRO and Vanilla DP are trained on the same xArm7 demonstrations with the same diffusion head, and Mirage is applied at test time to the Vanilla DP checkpoint. ARRO is rebuilt as in simulation and
segments the fingers and objects with zero-shot SAM~2~\cite{ravi2024sam2} as in the original, but sets the remaining
pixels to light gray so that the black fingers stay visible. In every frame, Mirage erases the CR5A with a mask projected from its kinematic
model, inpaints the hole and, using the measured depth, composites an xArm7 with its gripper at the same TCP pose. The joint angles of the drawn xArm7 come from inverse kinematics initialized with arm configurations from the demonstrations, and the arm is drawn by our renderer, which projects the surface points of each link with colors taken from the xArm7 training images.

\textbf{Results.} On the CR5A, whose arm and gripper both differ, AFP retains 84--100\% of its xArm7 success rate and the largest share of all methods on every task, whereas the best of the three baselines, Mirage, retains 40--89\% (Table~\ref{tab:real}). AFP succeeds in 62--96\% of the trials on the CR5A and outperforms
every baseline on all four tasks. Vanilla DP, whose observation contains the whole robot, is within 8
percentage points of AFP on the xArm7, yet on the CR5A it succeeds in at most 44\% of the trials and fails every trial on Ring on Peg. ARRO retains the real fingers. Even on the xArm7 it succeeds in only 4\% of the Ring on Peg trials, and on the other three tasks its success rate falls from 64--82\% to 26--70\%.
Mirage, which replaces the CR5A with a drawn xArm7, is the best baseline at 24--80\% but still falls
12--38 percentage points short of AFP.

\begin{table}[t]
  \vspace*{7.2pt}
  \centering
  \footnotesize
  \newcommand{\twoline}[2]{\begin{tabular}[b]{@{}c@{}}#1\\#2\end{tabular}}
  \newcommand{\st}{\makebox[11.5pt]{S} & \makebox[11.5pt]{T}}
  \setlength{\tabcolsep}{4pt}
  \caption{Real-Robot Results}
  \begin{lrbox}{\afptabbox}
  \begin{tabular}{l*{8}{c}}
    \toprule
    & \multicolumn{2}{c}{\twoline{Cup}{in Cup}} & \multicolumn{2}{c}{\twoline{Block}{on Block}}
      & \multicolumn{2}{c}{\twoline{Banana}{in Box}} & \multicolumn{2}{c}{\twoline{Ring}{on Peg}} \\
    \cmidrule(lr){2-3}\cmidrule(lr){4-5}\cmidrule(lr){6-7}\cmidrule(l){8-9}
    & \st & \st & \st & \st \\
    \midrule
    \rowcolor{oursrow} AFP (ours) & 96 & 96 & 94 & 92 & 88
      & 80 & 74 & 62 \\
    Mirage & 94 & 80 & 90 & 80 & 84 & 60 & 60
      & 24 \\
    ARRO & 82 & 70 & 74 & 52 & 64 & 26 & 4
      & 2 \\
    Vanilla DP & 98 & 44 & 96 & 30 & 86 & 22
      & 66 & 0 \\
    \bottomrule
  \end{tabular}
  \end{lrbox}\usebox{\afptabbox}
  \afptabnote{Success rates (\%) per task over 50 trials on the
    source xArm7 (S) and on the CR5A with the LMG-90 gripper (T). The retained share quoted in the text is T/S.}
  \label{tab:real}
\end{table}

\section{Limitations}

\textbf{Scene representation.} Our scene view is a top-down grid over the table in which each cell records only the
highest visible point, and the action field is defined on the same grid. The scene view therefore cannot represent the space beneath overhanging structures (e.g., the lower levels of a shelf) or structures on vertical surfaces, so we
consider tabletop manipulation only. Layering the grid along the height would extend the scene view and the action
field to three dimensions, so that they can represent such space and structures. We leave this extension to future work.

\textbf{Robot erasure.} Erasure relies on camera calibration, a robot model and RGB-D images. On hardware it deletes
every point inside the projected silhouette of the robot model, including object points in front of the arm. Cells whose points are lost in this way in both cameras fall back to memory; in a synthetic Block on Block sequence, there are 1.1 such cells per frame on average and at most 9. In simulation it uses instance segmentation and hardly deletes object points. Values in memory can also become stale: cells that a carried object has passed over, and that have remained under the arm ever since, keep the object's height and color until a camera sees them again.

\textbf{Embodiment differences.} AFP outputs TCP pose offsets and an open/close command, which each robot's own
controller executes, so, like Mirage and Adapt3R, it assumes that the target robot can produce the same end-effector
motion as the source robot. End effectors other than parallel grippers, such as suction cups or multi-fingered hands, and motions
beyond the target arm's reach or joint limits violate this assumption and are beyond our scope. The policy also
has no knowledge of a new gripper's grip force or finger friction. Some failures after a gripper swap may stem from
these mechanical properties.

\section{Conclusion}

This work presents the Action Field Policy (AFP) and shows that a policy can act on the relation between the robot and
the scene without seeing the robot. AFP predicts an action chunk for every cell of a grid over the table and executes
only the one at the gripper's cell, so that the relation is expressed by where the output is read; the heightmap it
observes has the arm and the gripper deleted and hardly changes with the embodiment. In simulation and on hardware,
policies trained on one robot transfer zero-shot to new arms and grippers, retaining 86--100\% and
84--100\% of their source success rates, respectively, the largest share among the compared methods on every task. These results
indicate that, in tabletop manipulation with parallel grippers, the robot need not appear in a policy's observation,
which offers a way to reuse demonstrations across arms and grippers.

\bibliographystyle{IEEEtran}
\bibliography{refs}

\begin{thebibliography}{10}
\providecommand{\url}[1]{#1}
\csname url@samestyle\endcsname
\providecommand{\newblock}{\relax}
\providecommand{\bibinfo}[2]{#2}
\providecommand{\BIBentrySTDinterwordspacing}{\spaceskip=0pt\relax}
\providecommand{\BIBentryALTinterwordstretchfactor}{4}
\providecommand{\BIBentryALTinterwordspacing}{\spaceskip=\fontdimen2\font plus
\BIBentryALTinterwordstretchfactor\fontdimen3\font minus
  \fontdimen4\font\relax}
\providecommand{\BIBforeignlanguage}[2]{{%
\expandafter\ifx\csname l@#1\endcsname\relax
\typeout{** WARNING: IEEEtran.bst: No hyphenation pattern has been}%
\typeout{** loaded for the language `#1'. Using the pattern for}%
\typeout{** the default language instead.}%
\else
\language=\csname l@#1\endcsname
\fi
#2}}
\providecommand{\BIBdecl}{\relax}
\BIBdecl

\bibitem{chi2023diffusion}
C.~Chi \emph{et~al.}, ``Diffusion policy: Visuomotor policy learning via action
  diffusion,'' \emph{Int. J. Robot. Res.}, vol.~44, no. 10--11, pp. 1684--1704,
  Sep. 2025.

\bibitem{zhao2023act}
T.~Z. Zhao, V.~Kumar, S.~Levine, and C.~Finn, ``Learning fine-grained bimanual
  manipulation with low-cost hardware,'' in \emph{Proc. Robot.: Sci. Syst.},
  2023.

\bibitem{chen2024mirage}
L.~Y. Chen, K.~Dharmarajan, K.~Hari, C.~Xu, Q.~Vuong, and K.~Goldberg,
  ``{MIRAGE}: Cross-embodiment zero-shot policy transfer with cross-painting,''
  in \emph{Proc. Robot.: Sci. Syst.}, 2024.

\bibitem{dehaan2019causal}
P.~de~Haan, D.~Jayaraman, and S.~Levine, ``Causal confusion in imitation
  learning,'' in \emph{Proc. Adv. Neural Inf. Process. Syst.}, vol.~32, 2019.

\bibitem{fang2026ved}
H.~Fang \emph{et~al.}, ``Rethinking visual embodiment dependence in visuomotor
  policies,'' 2026, arXiv:2609.16815.

\bibitem{lepert2025shadow}
M.~Lepert, R.~Doshi, and J.~Bohg, ``{SHADOW}: Leveraging segmentation masks for
  cross-embodiment policy transfer,'' in \emph{Proc. Conf. Robot Learn.}, 2024,
  pp. 3536--3550.

\bibitem{chen2024roviaug}
L.~Y. Chen \emph{et~al.}, ``{RoVi-Aug}: Robot and viewpoint augmentation for
  cross-embodiment robot learning,'' in \emph{Proc. Conf. Robot Learn.}, 2024,
  pp. 209--233.

\bibitem{mirjalili2025arro}
R.~Mirjalili, T.~J{\"u}lg, F.~Walter, and W.~Burgard, ``Augmented reality for
  {RObots} ({ARRO}): Pointing visuomotor policies towards visual robustness,''
  \emph{IEEE Robot. Autom. Lett.}, vol.~11, no.~4, pp. 4785--4792, Apr. 2026.

\bibitem{wilcox2025adapt3r}
A.~Wilcox, M.~Ghanem, M.~Moghani, P.~Barroso, B.~Joffe, and A.~Garg,
  ``{Adapt3R}: Adaptive {3D} scene representation for domain transfer in
  imitation learning,'' in \emph{Proc. Conf. Robot Learn.}, 2025, pp.
  1486--1514.

\bibitem{wang2026palm}
R.~Wang, Z.~Zhuang, D.~Kragic, and F.~T. Pokorny, ``{PALM}: Enhanced
  generalizability for local visuomotor policies via perception alignment,''
  \emph{IEEE Robot. Autom. Lett.}, vol.~11, no.~4, pp. 4865--4872, Apr. 2026.

\bibitem{devin2017modular}
C.~Devin, A.~Gupta, T.~Darrell, P.~Abbeel, and S.~Levine, ``Learning modular
  neural network policies for multi-task and multi-robot transfer,'' in
  \emph{Proc. IEEE Int. Conf. Robot. Autom.}, 2017, pp. 2169--2176.

\bibitem{chen2018hcp}
T.~Chen, A.~Murali, and A.~Gupta, ``Hardware conditioned policies for
  multi-robot transfer learning,'' in \emph{Proc. Adv. Neural Inf. Process.
  Syst.}, vol.~31, 2018.

\bibitem{patel2025getzero}
A.~Patel and S.~Song, ``{GET-Zero}: Graph embodiment transformer for zero-shot
  embodiment generalization,'' in \emph{Proc. IEEE Int. Conf. Robot. Autom.},
  2025, pp. 14\,262--14\,269.

\bibitem{oxe2023}
{Open X-Embodiment Collaboration} \emph{et~al.}, ``Open {X-Embodiment}: Robotic
  learning datasets and {RT-X} models,'' in \emph{Proc. IEEE Int. Conf. Robot.
  Autom.}, 2024, pp. 6892--6903.

\bibitem{octo2024}
{Octo Model Team} \emph{et~al.}, ``Octo: An open-source generalist robot
  policy,'' in \emph{Proc. Robot.: Sci. Syst.}, 2024.

\bibitem{doshi2024crossformer}
R.~Doshi, H.~R. Walke, O.~Mees, S.~Dasari, and S.~Levine, ``Scaling
  cross-embodied learning: One policy for manipulation, navigation, locomotion
  and aviation,'' in \emph{Proc. Conf. Robot Learn.}, 2024, pp. 496--512.

\bibitem{wang2024hpt}
L.~Wang, X.~Chen, J.~Zhao, and K.~He, ``Scaling proprioceptive-visual learning
  with heterogeneous pre-trained transformers,'' in \emph{Proc. Adv. Neural
  Inf. Process. Syst.}, vol.~37, 2024, pp. 124\,420--124\,450.

\bibitem{black2024pi0}
K.~Black \emph{et~al.}, ``$\pi_0$: A vision-language-action flow model for
  general robot control,'' in \emph{Proc. Robot.: Sci. Syst.}, 2025.

\bibitem{zha2026lap}
L.~Zha \emph{et~al.}, ``{LAP}: Language-action pre-training enables zero-shot
  cross-embodiment transfer,'' in \emph{Proc. Robot.: Sci. Syst.}, 2026.

\bibitem{hu2022know}
E.~S. Hu, K.~Huang, O.~Rybkin, and D.~Jayaraman, ``Know thyself: Transferable
  visual control policies through robot-awareness,'' in \emph{Proc. Int. Conf.
  Learn. Represent.}, 2022.

\bibitem{piseno2026cloak}
M.~Piseno, G.~Tevet, and C.~K. Liu, ``Cloak: Zero-shot cross-embodiment
  manipulation by masking the end-effector from the {VLA},'' 2026,
  arXiv:2606.22836.

\bibitem{kareer2024egomimic}
S.~Kareer \emph{et~al.}, ``{EgoMimic}: Scaling imitation learning via
  egocentric video,'' in \emph{Proc. IEEE Int. Conf. Robot. Autom.}, 2025, pp.
  13\,226--13\,233.

\bibitem{xu2026lidea}
Y.~Xu \emph{et~al.}, ``{LIDEA}: Human-to-robot imitation learning via implicit
  feature distillation and explicit geometry alignment,'' 2026,
  arXiv:2604.10677.

\bibitem{zeng2018vpg}
A.~Zeng, S.~Song, S.~Welker, J.~Lee, A.~Rodriguez, and T.~Funkhouser,
  ``Learning synergies between pushing and grasping with self-supervised deep
  reinforcement learning,'' in \emph{Proc. IEEE/RSJ Int. Conf. Intell. Robots
  Syst.}, 2018, pp. 4238--4245.

\bibitem{zeng2020transporter}
A.~Zeng \emph{et~al.}, ``Transporter networks: Rearranging the visual world for
  robotic manipulation,'' in \emph{Proc. Conf. Robot Learn.}, 2020, pp.
  726--747.

\bibitem{shridhar2021cliport}
M.~Shridhar, L.~Manuelli, and D.~Fox, ``{CLIPort}: What and where pathways for
  robotic manipulation,'' in \emph{Proc. Conf. Robot Learn.}, 2021, pp.
  894--906.

\bibitem{zhou2023hacman}
W.~Zhou, B.~Jiang, F.~Yang, C.~Paxton, and D.~Held, ``{HACMan}: Learning hybrid
  actor-critic maps for {6D} non-prehensile manipulation,'' in \emph{Proc.
  Conf. Robot Learn.}, 2023, pp. 241--265.

\bibitem{huang2026amp}
H.~Huang \emph{et~al.}, ``Action map policy: Learning {3D} closed-loop
  manipulation via pixel classification,'' 2026, arXiv:2607.10706.

\bibitem{shridhar2022peract}
M.~Shridhar, L.~Manuelli, and D.~Fox, ``{Perceiver-Actor}: A multi-task
  transformer for robotic manipulation,'' in \emph{Proc. Conf. Robot Learn.},
  2022, pp. 785--799.

\bibitem{goyal2023rvt}
A.~Goyal, J.~Xu, Y.~Guo, V.~Blukis, Y.-W. Chao, and D.~Fox, ``{RVT}: Robotic
  view transformer for {3D} object manipulation,'' in \emph{Proc. Conf. Robot
  Learn.}, 2023, pp. 694--710.

\bibitem{gervet2023act3d}
T.~Gervet, Z.~Xian, N.~Gkanatsios, and K.~Fragkiadaki, ``{Act3D}: {3D} feature
  field transformers for multi-task robotic manipulation,'' in \emph{Proc.
  Conf. Robot Learn.}, 2023, pp. 3949--3965.

\bibitem{khansari2011seds}
S.~M. Khansari-Zadeh and A.~Billard, ``Learning stable nonlinear dynamical
  systems with {Gaussian} mixture models,'' \emph{IEEE Trans. Robot.}, vol.~27,
  no.~5, pp. 943--957, Oct. 2011.

\bibitem{urain2020imitationflow}
J.~Urain, M.~Ginesi, D.~Tateo, and J.~Peters, ``{ImitationFlow}: Learning deep
  stable stochastic dynamic systems by normalizing flows,'' in \emph{Proc.
  IEEE/RSJ Int. Conf. Intell. Robots Syst.}, 2020, pp. 5231--5237.

\bibitem{yang2024equivact}
J.~Yang, C.~Deng, J.~Wu, R.~Antonova, L.~Guibas, and J.~Bohg, ``{EquivAct}:
  {SIM(3)}-equivariant visuomotor policies beyond rigid object manipulation,''
  in \emph{Proc. IEEE Int. Conf. Robot. Autom.}, 2024, pp. 9249--9255.

\bibitem{wang2024equidiff}
D.~Wang \emph{et~al.}, ``Equivariant diffusion policy,'' in \emph{Proc. Conf.
  Robot Learn.}, 2024, pp. 48--69.

\bibitem{ze2024dp3}
Y.~Ze, G.~Zhang, K.~Zhang, C.~Hu, M.~Wang, and H.~Xu, ``{3D} diffusion policy:
  Generalizable visuomotor policy learning via simple {3D} representations,''
  in \emph{Proc. Robot.: Sci. Syst.}, 2024.

\bibitem{ke2024diffuser}
T.-W. Ke, N.~Gkanatsios, and K.~Fragkiadaki, ``{3D} diffuser actor: Policy
  diffusion with {3D} scene representations,'' in \emph{Proc. Conf. Robot
  Learn.}, 2024, pp. 1949--1974.

\bibitem{ronneberger2015unet}
O.~Ronneberger, P.~Fischer, and T.~Brox, ``{U-Net}: Convolutional networks for
  biomedical image segmentation,'' in \emph{Proc. Int. Conf. Med. Image Comput.
  Comput.-Assist. Intervent.}, 2015, pp. 234--241.

\bibitem{perez2018film}
E.~Perez, F.~Strub, H.~de~Vries, V.~Dumoulin, and A.~Courville, ``{FiLM}:
  Visual reasoning with a general conditioning layer,'' in \emph{Proc. AAAI
  Conf. Artif. Intell.}, vol.~32, no.~1, 2018.

\bibitem{mandlekar2023mimicgen}
A.~Mandlekar \emph{et~al.}, ``{MimicGen}: A data generation system for scalable
  robot learning using human demonstrations,'' in \emph{Proc. Conf. Robot
  Learn.}, 2023, pp. 1820--1864.

\bibitem{zhu2020robosuite}
Y.~Zhu \emph{et~al.}, ``robosuite: A modular simulation framework and benchmark
  for robot learning,'' 2020, arXiv:2009.12293.

\bibitem{ho2020ddpm}
J.~Ho, A.~Jain, and P.~Abbeel, ``Denoising diffusion probabilistic models,'' in
  \emph{Proc. Adv. Neural Inf. Process. Syst.}, vol.~33, 2020, pp. 6840--6851.

\bibitem{song2021ddim}
J.~Song, C.~Meng, and S.~Ermon, ``Denoising diffusion implicit models,'' in
  \emph{Proc. Int. Conf. Learn. Represent.}, 2021.

\bibitem{ravi2024sam2}
N.~Ravi \emph{et~al.}, ``{SAM 2}: Segment anything in images and videos,'' in
  \emph{Proc. Int. Conf. Learn. Represent.}, 2025.

\end{thebibliography}

\end{document}